\documentclass[11pt,a4paper]{article}
\usepackage[T1]{fontenc}
\usepackage{lmodern,mathpazo,microtype,amsmath,booktabs,array,graphicx,xcolor,tikz}
\usepackage[left=25mm,right=25mm,top=23mm,bottom=24mm,footskip=13mm]{geometry}
\usetikzlibrary{plotmarks}
\usepackage{caption,titlesec}
\usepackage[bookmarksnumbered,colorlinks=true]{hyperref}
\definecolor{ink}{HTML}{24212A}
\definecolor{violet}{HTML}{685687}
\definecolor{lilac}{HTML}{B4A9C9}
\definecolor{teal}{HTML}{246878}
\definecolor{instructiongold}{HTML}{FFE16A}
\definecolor{coverTint}{HTML}{E1F2FF}
\definecolor{humanTint}{HTML}{FFE7CD}
\definecolor{plannerTint}{HTML}{EBE4FF}
\definecolor{flowTint}{HTML}{7252D5}

\definecolor{mixFixed}{HTML}{E06821}
\definecolor{mixBandit}{HTML}{3168ED}
\definecolor{mixGrid}{HTML}{DDE5F1}
\definecolor{mixAxis}{HTML}{56667A}
\definecolor{orangeInk}{HTML}{A8430D}
\definecolor{blueInk}{HTML}{204EAC}
\definecolor{headTint}{HTML}{E6F2FF}
\definecolor{totalTint}{HTML}{FFF1D9}
\definecolor{ruleTint}{HTML}{678BD4}
\definecolor{cueTint}{HTML}{1E53AD}

\definecolor{heat1}{HTML}{F0EFFD}
\definecolor{heat2}{HTML}{D9D7FC}
\definecolor{heat3}{HTML}{B3AAF9}
\definecolor{heat4}{HTML}{7541EB}
\definecolor{heat5}{HTML}{4318B0}
\definecolor{catalogInk}{HTML}{2B2A39}
\definecolor{catalogLabel}{HTML}{484753}
\definecolor{catalogMuted}{HTML}{666477}
\definecolor{catalogRule}{HTML}{E4E3EB}
\definecolor{catalogHead}{HTML}{F9F9FB}

\definecolor{goalFill}{HTML}{EDE6FF}
\definecolor{goalBar}{HTML}{8059E6}
\definecolor{goalInk}{HTML}{5337A5}
\definecolor{heightFill}{HTML}{DAEDFF}
\definecolor{heightBar}{HTML}{3784F7}
\definecolor{heightInk}{HTML}{204DAA}
\definecolor{hueFill}{HTML}{FFE6CE}
\definecolor{hueBar}{HTML}{F78439}
\definecolor{hueInk}{HTML}{963907}
\definecolor{distanceFill}{HTML}{CCF5EA}
\definecolor{distanceBar}{HTML}{15B69A}
\definecolor{distanceInk}{HTML}{096450}

\hypersetup{linkcolor=violet,citecolor=violet,urlcolor=teal,
 pdfauthor={Astribot Team},
 pdftitle={Lumo-2-PT: Post-Training Lumo-2 for Fine-Grained Language Control}}
\graphicspath{{figures/}}
\DeclareCaptionFont{accent}{\color{blueInk}}
\titleformat{\section}{\large\bfseries}{\thesection.}{.48em}{}
\titleformat{\subsection}{\normalsize\bfseries}{\thesubsection}{.55em}{}
\titlespacing*{\section}{0pt}{11pt plus 2pt}{4pt}
\titlespacing*{\subsection}{0pt}{8pt plus 2pt}{2pt}
\renewcommand{\arraystretch}{1.21}
\newcommand{\piHalf}{\ensuremath{\pi_{0.5}}}
\newcommand{\shelfcue}[1]{\textcolor{cueTint}{\textbf{#1}}}
\newsavebox{\promptbody}
\newcommand{\plannerprompt}[3]{\par\noindent\begingroup
  \setlength{\fboxsep}{6pt}\setlength{\fboxrule}{.5pt}\sbox{\promptbody}{\begin{minipage}{\dimexpr\linewidth-2\fboxsep-2\fboxrule\relax}
      \small
      \begin{minipage}{.155\linewidth}
        \raggedright\sffamily\bfseries\color{#1Ink}#2
      \end{minipage}\hfill
      \begin{minipage}{.825\linewidth}
        \raggedright #3
      \end{minipage}
    \end{minipage}}\fcolorbox{#1Bar!42}{#1Fill!18}{\rlap{\hspace*{-\fboxsep}\raisebox{\dimexpr-\dp\promptbody-\fboxsep\relax}[0pt][0pt]{\color{#1Fill}\rule{.17\linewidth}{\dimexpr\ht\promptbody+\dp\promptbody+2\fboxsep\relax}}}\rlap{\hspace*{-\fboxsep}\raisebox{\dimexpr-\dp\promptbody-\fboxsep\relax}[0pt][0pt]{\color{#1Bar}\rule{2pt}{\dimexpr\ht\promptbody+\dp\promptbody+2\fboxsep\relax}}}\usebox{\promptbody}}\endgroup\par}

\makeatletter
\def\CT@arc@{\color{ruleTint}}
\makeatother
\newcommand{\rowband}[2]{\noalign{{\color{#1}\hrule height #2bp}\vskip-#2bp}}
\newcommand{\headband}[1]{\rowband{headTint}{#1}}
\newcommand{\totalband}[1]{\noalign{\vskip\aboverulesep
  {\color{totalTint}\hrule height #1bp}\vskip-#1bp\vskip-\aboverulesep}}
\newcommand{\scenepanel}[1]{\makebox[.321\linewidth]{\sffamily\footnotesize #1}}
\newcommand{\filmstrip}[4]{\includegraphics[width=\linewidth]{#1}\\[-2pt]
  \scenepanel{#2}\hfill\scenepanel{#3}\hfill\scenepanel{#4}\par}
\newcommand{\sourceentry}[2]{\href{#1}{\textit{#2}}}
\makeatletter
\newcommand{\namedanchor}[1]{\phantomsection
  \let\@currentlabel\@empty
  \def\@currentlabelname{#1}}
\makeatother
\title{Lumo-2-PT: Post-Training Lumo-2 for Fine-Grained Language Control}
\author{Astribot Team}
\date{}
\begin{document}
\color{ink}
\thispagestyle{empty}
\ifcsname lx@frontmatterhere\endcsname
\maketitle
\begin{center}
  \includegraphics[width=34mm]{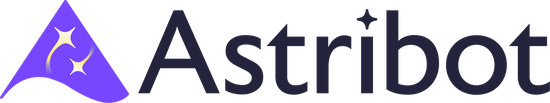}\par
  \textit{\ldots{} with a human operator or an LLM planner in command}\par
\else
\begin{center}
  \setlength{\parskip}{2.5pt}
  \namedanchor{Title}\label{sec:title}\includegraphics[width=34mm]{astribot_wordmark.png}\par
  \vspace{3mm}
  {\color{lilac}\rule{\linewidth}{.65pt}}\par
  \vspace{2mm}
  {\fontsize{26}{30}\selectfont\bfseries Lumo-2-PT: Post-Training Lumo-2\\
   for Fine-Grained Language Control\par}
  {\fontsize{12}{14}\selectfont\itshape\color{ink!55!violet}\ldots{} with a human operator or an LLM planner in command\par}
  {\color{lilac}\rule{\linewidth}{.65pt}}\par
  \vspace{1mm}
  \namedanchor{Astribot Team}\label{sec:byline}{\large\bfseries Astribot Team\par}
\fi
  {\small \hyperref[sec:authors]{Author list and contributions}}\par
  \vspace{2mm}
  \namedanchor{Abstract}\label{sec:abstract}{\large\bfseries Abstract}
\end{center}

We present Lumo-2-PT (PT stands for post-training), a vision--language--action (VLA) policy that follows \textbf{fine-grained} manipulation instructions one movement at a time.
A human can specify the gripper, object and destination for the next movement in fine-grained natural language,
e.g., ``Use the \textbf{left gripper} to place the held \textbf{black can} on the \textbf{right side} of the \textbf{middle layer} of the \textbf{black storage rack}.''
Moreover, a large language model (LLM) planner can use the same interface to direct the robot over a longer task.
Post-training a VLA to follow such instructions reliably is challenging.
Fine-tuning on pooled demonstrations can improve one skill while a previously learned grasp gets forgotten.
To address these difficulties,
we use verbs and verb phrases as action-type labels for individual movements in 356 hours of teleoperated demonstrations on the Astribot S1.
A bandit adjusts the sampling probability of each of 15~\mbox{action-types} based on its validation loss.
Compared with fixed sampling, the bandit lowers validation loss both on average and for most individual action-types.
We apply this post-training recipe to Lumo-2 and \piHalf{} on the same dataset to obtain Lumo-2-PT and \piHalf{}-SFT, respectively.
Both on the physical Astribot S1 and in simulation, Lumo-2-PT achieves a higher overall success rate than pretrained Lumo-2 in following fine-grained instructions.
On the physical robot, Lumo-2-PT also outperforms \piHalf{}-SFT on both individual commands and human-written command sequences.
We further demonstrate that Lumo-2-PT can serve as the execution policy for an LLM planner on a long-horizon shelving task.
Given a high-level goal, GPT-6.1 Sol plans a sequence of object transfers, and Lumo-2-PT executes the fine-grained instructions for each transfer.

\vspace{3mm}
\begin{minipage}{\linewidth}
\centering
\newcommand{\instructionterm}[1]{{\setlength{\fboxsep}{.45pt}\kern-.45pt\colorbox{instructiongold}{\textcolor{ink}{\textbf{\vphantom{lp}#1}}}\kern-.45pt}}
\begin{tikzpicture}[x=1mm,y=1mm,>=stealth,
  caller/.style={anchor=west,rounded corners=1.6pt,fill=humanTint,
    text=ink,minimum width=31mm,minimum height=7mm,inner sep=0pt,
    font=\sffamily\fontsize{8.5}{10}\selectfont},
  flow/.style={draw=flowTint,line width=.8pt}]
  \node[caller] (operator) at (0,5.7) {Human operator};
  \node[caller,fill=plannerTint] (planner) at (0,-5.7) {GPT-6.1 Sol planner};
  \node[text=violet,font=\sffamily\scriptsize,inner sep=0pt] at (15.5,0) {or};
  \node[anchor=west,fill=coverTint,text=ink,rounded corners=2pt,
        inner xsep=2.2mm,inner ysep=2.2mm] (instruction) at (38.5,0) {\parbox{83mm}{\raggedright
      {\sffamily\fontsize{8.2}{10}\selectfont\color{blueInk} Natural-language instruction\par}
      \vspace{1.6pt}{\fontsize{11.2}{13.4}\selectfont
      Use the \instructionterm{left gripper} to place the held \instructionterm{black can}
      on the \instructionterm{right side} of the \instructionterm{middle layer}\\
      of the black storage rack.\par}}};
  \node[align=center,inner sep=0pt] (policy) at (145,0)
       {\sffamily\bfseries\normalsize Lumo-2-PT\\[-1pt]\sffamily\footnotesize on Astribot S1};
  \draw[flow] (operator.east) -- (34.5,5.7) -- (34.5,-5.7) -- (planner.east);
  \draw[flow,->] (34.5,0) -- (instruction.west);
  \draw[flow,->] (instruction.east) -- ([xshift=-2pt]policy.west);
\end{tikzpicture}\par\vspace{2mm}
\begin{tikzpicture}
  \node[anchor=south west,inner sep=0pt,outer sep=0pt] (frames) at (0,0)
    {\includegraphics[width=\linewidth]{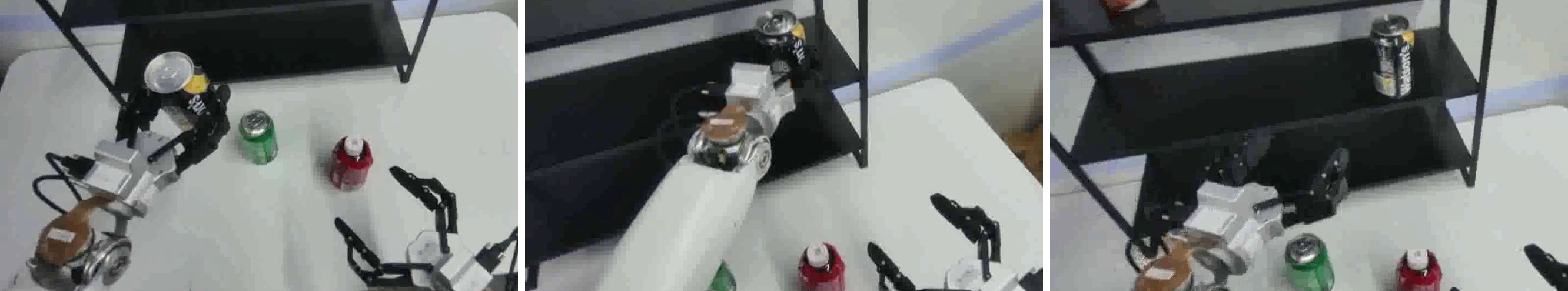}};
  \begin{scope}[x={(frames.south east)},y={(frames.north west)},
    can corner/.style={draw=teal!28!white,line width=.8pt,
      preaction={draw=ink!80,line width=1.6pt}}]
    \draw[can corner] (.876,.963) -- (.870,.963) -- (.870,.923)
                (.899,.963) -- (.905,.963) -- (.905,.923)
                (.876,.647) -- (.870,.647) -- (.870,.687)
                (.899,.647) -- (.905,.647) -- (.905,.687);
  \end{scope}
\end{tikzpicture}\\[-2pt]
\scenepanel{\textbf{(a)} 1:30 \enspace Held in left gripper}\hfill
\scenepanel{\textbf{(b)} 1:36 \enspace Reaching across}\hfill
\scenepanel{\textbf{(c)} 1:47 \enspace Released on the right}
\captionof{figure}{A human or a planner specifies the next movement entirely in words.
Here Lumo-2-PT executes a human-written command, leaving the can upright on the right side of the middle shelf.
Section~\ref{sec:planner} evaluates commands issued by an LLM planner.}\label{fig:language-interface}
\end{minipage}

\clearpage
\section{Introduction}\label{sec:introduction}
\begin{flushright}
\begin{minipage}{.85\linewidth}
\raggedright\small
\textit{\textquotedblleft{}Most automation works far better as a part of a whole \ldots\textquotedblright{}}\par
\textit{\textquotedblleft{}Perhaps all together, we can make a greater impossibility come true.\textquotedblright{}}\par
\raggedleft ---Vernor Vinge, \textit{A Fire Upon the Deep}, Prologue
\end{minipage}
\end{flushright}
\begin{minipage}[c]{.735\linewidth}
\setlength{\parskip}{5pt}
Consider the use-case as in Fig.~\ref{fig:language-interface}.
The Astribot S1, shown at right, is a humanoid robot with an omnidirectional mobile base and two arms~\cite{astribots1}.
Each arm has seven degrees of freedom and ends in a parallel-jaw gripper.
The left gripper holds the black can in~(a) and leaves it upright on the right side of the middle shelf in~(c).
A robot can select the requested can, use the correct hand and still tip the can over when it opens its gripper.
A task-level score alone tells us little about which skill to improve.
Selecting the wrong can and releasing the right one poorly can give the same score.

GPT-6 Astra can interpret visual input, write code and use tools across a sequence of steps~\cite{astra}.
Which tool should such a model call when a step requires contact with an object?
A planner can read sensors and command motion through the robot manufacturer's software development kit (SDK).
It can segment an object with SAM~3~\cite{sam3} or plan a collision-free arm motion with cuRobo~\cite{curobo},
as in ENPIRE~\cite{enpire}.
Also, the planner can call a learned vision--language--action (VLA) policy that uses the natural language instruction and camera view to guide the gripper through contact and release.

For this placement, a human operator and an LLM planner can issue the same sentence.
Neither needs to encode the middle shelf as a waypoint or supply a pose for the gripper.
This also gives us a unit for supervision.
We can isolate the movement in a demonstration, describe it in the words a caller would use, and later check whether the can reached the requested spot upright.
\end{minipage}\hfill
\begin{minipage}[c]{.235\linewidth}
\centering
\namedanchor{Astribot S1}\label{fig:astribot-s1}\includegraphics[height=86mm]{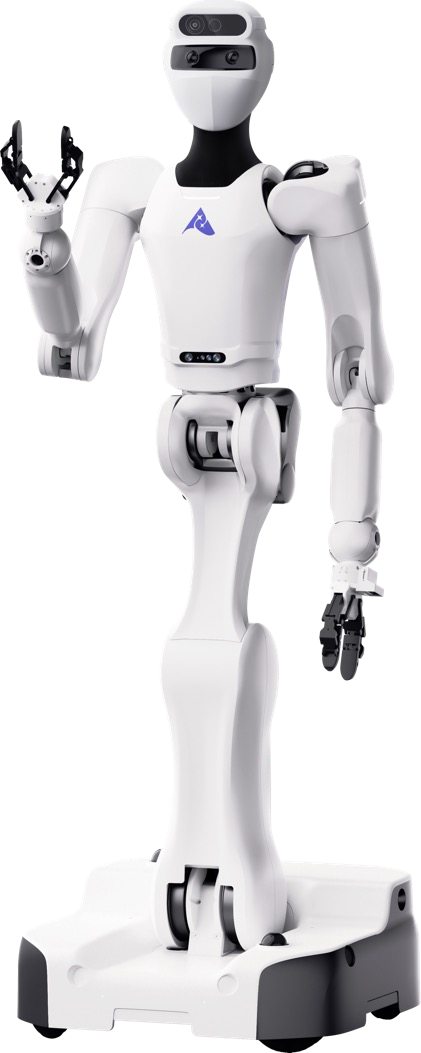}\par
\vspace{4pt}
{\footnotesize\textbf{Astribot S1}\\
From Fig.~5 of~\cite{astribots1}\\
(\href{https://creativecommons.org/licenses/by/4.0/}{CC BY 4.0})\par}
\end{minipage}

We study the execution side of this problem by post-training Lumo-2~\cite{lumo}.
In conventional supervised fine-tuning (SFT), the policy practices each movement in proportion to its frequency in the pooled demonstrations.
A shared policy can improve on one grasp while losing a grasp it learned earlier.
A single average over the pool can conceal both changes.
To address this trade-off,
we annotate each segment with a natural language instruction and assign it an action-type such as \textit{grasp}, \textit{place} or \textit{stabilize/support}.
A bandit adjusts how often we sample each action-type based on its validation loss,
so the sampling weights need no manual tuning.

In our first S1 test, we run five trials per action-type.
Five of the 14 action-types gain one success each with adaptive sampling.
The difference is smaller on a second test that gives five trials to each instruction and includes grasps from several task families.
We then study what a planner can ask this policy to do.
First we fix the language instructions, so that each policy attempts the same movements.
We can then distinguish putting an object in a bag from doing so while the other hand holds it open.
Finally, we compare two ways to sort nine objects onto a rack.
In \mbox{Planner + VLA}, GPT-6.1 Sol plans the transfers and Lumo-2-PT executes them.
In \mbox{Planner + SDK}, GPT-6 Astra calls motion primitives through the S1 SDK.
We score each grasp and placement, along with the retraction that readies the gripper for its next command.

\section{Related work}\label{sec:related-work}
\textbf{Language as a control interface.}
Interactive Language guides tabletop manipulation with successive human instructions~\cite{interactive}.
SayCan chooses among skills using both a language model and an estimate of what the robot can execute~\cite{saycan}.
With language coaching, a human can guide $\pi_{0.7}$ through an unfamiliar task such as operating an air fryer~\cite{pi07}.
Here we hold a coaching sequence fixed across policies and score whether each movement uses the requested hand, object and destination.
Following earlier work on VLA adaptation~\cite{openvla}, we fine-tune Lumo-2~\cite{lumo} and Physical Intelligence's open-source \piHalf{}~\cite{pi05} on the same S1 demonstrations.

\textbf{Planning and execution.}
Galaxea G0 and Gemini Robotics 1.5 pair a vision--language planner with a VLA~\cite{galaxea,gemini}.
Robix pairs GR-3 with Robix-32B, Gemini 2.5 Pro or GPT-4o~\cite{robix}.
In Astribot's DuoCore-FS, a jointly trained action expert reads the slow model's latent representations asynchronously~\cite{duocore}.
In our system, the VLA receives each fine-grained instruction as a sentence.

Hi Robot~\cite{hirobot} trains the two policies in its language-based hierarchy separately.
Its high-level model learns from skill annotations and synthetic interactions to choose a language command and revise it when the user intervenes.
Its low-level $\pi_0$ policy learns to generate continuous action chunks by flow matching on teleoperated demonstrations and skill-labeled segments.
In its baselines, an expert issues commands or GPT-4o chooses among common skill labels for the same trained executor.
Our post-training focuses on the executor.
We compare fixed sampling with a bandit over action-types and score hand choice, object selection and placement under identical human-written commands (Sec.~\ref{sec:coaching}).
For multi-step shelving, we use GPT-6.1 Sol off the shelf to plan subtasks for Lumo-2-PT (Bandit).
GPT-6.1 Terra can prepare the VLA calls and monitor execution (Sec.~\ref{sec:planner}).

On RoboMME, a learned completion monitor determines when to ask Astra for the next subgoal for \piHalf{}~\cite{astrarobomme}.
Astra-Guide augments VLA prompts with spatial targets and permits direct corrections to end-effector motion~\cite{astraguide}.
Harness VLA combines a frozen VLA for contact-rich motion with analytic primitives~\cite{harnessvla}, while FluxVLA supports direct Astra control in LIBERO~\cite{fluxvla}.

\textbf{Learning a sampling distribution.}
DoReMi estimates domain weights with a proxy model and transfers them to a larger model~\cite{doremi}.
Skill-It adapts sampling using dependencies among skills~\cite{skillit}.
We group examples by action-type across tasks.
We measure the policy's progress on each action-type and use those measurements to choose the next window's training mixture.

\textbf{Robot harnesses.}
In Astribot's PHILIA~\cite{philia}, a gateway on each robot lets an assistant request observations, invoke policies and track their progress.
Inner Monologue~\cite{innermonologue} feeds scene descriptions and the outcomes of earlier actions back to a language planner.
Thea~\cite{thea} maintains a scene graph and uses a separate evaluator to decide when to stop an action and whether it succeeded.
Our harness lets us test the same VLA with human instructions, with instructions generated one at a time by a planner or with sequences prepared by an orchestrator.

\section{Post-training method}\label{sec:method}
\subsection{Defining and annotating a movement}\label{sec:annotation}
An instruction can cover a task of up to three minutes (pack a shopping bag), an operation on one object (put the umbrella in the bag), or one continuous gripper movement (grasp the umbrella).
We segment each demonstration into continuous gripper movements and annotate each segment with a single, self-contained instruction.
In Fig.~\ref{fig:annotation}(b), the grasp ends and the placement begins at 9.33\,s.

A grasp instruction can give only the goal, specify the gripper and contact region, or also prescribe the approach.
We use the middle level.
In Fig.~\ref{fig:annotation}, the left gripper must grasp the jar by its white handle and the right gripper must grasp the umbrella by its middle.
Each instruction must identify its target on its own.
For motion, \emph{forward} means away from the robot and \emph{backward} means toward it.

\begin{figure}[!htb]
  \centering
  \includegraphics[width=\linewidth]{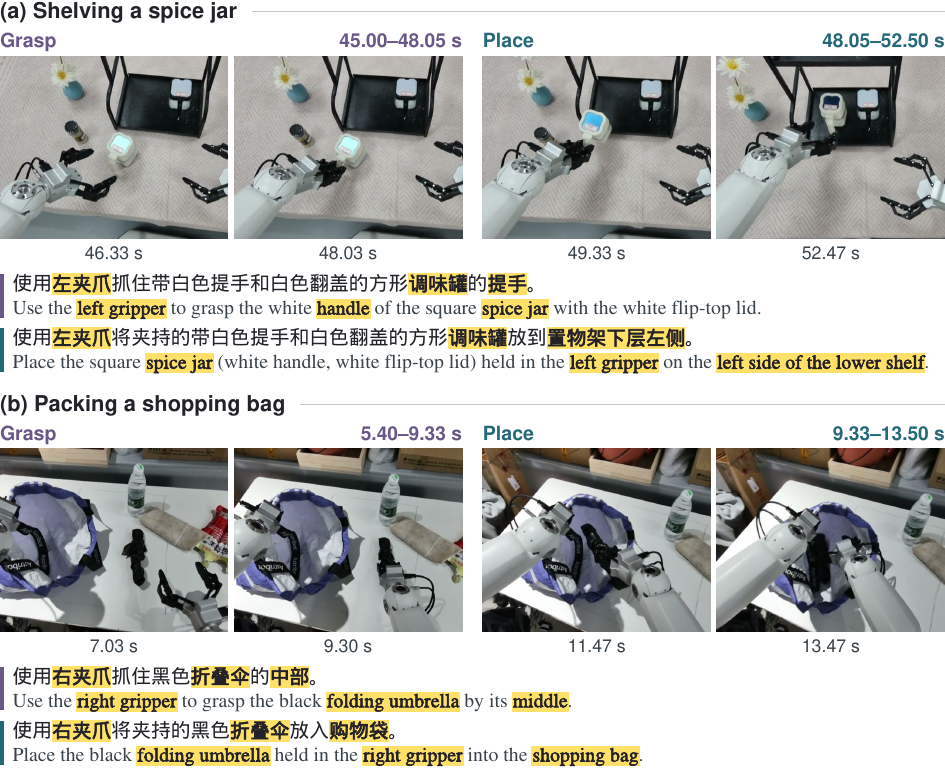}
  \caption{Two AI-annotated demonstrations.
  Each Chinese instruction appears above its English translation.
  In both languages, gold highlights mark the gripper, the object and either the point of contact (\textit{grasp}) or the destination (\textit{place}).
  Times above the frames give the annotated intervals, and times below mark individual frames in the original video.}\label{fig:annotation}
\end{figure}

\subsection{A shared vocabulary of action-types}\label{sec:action-vocabulary}
We index each segment by its task and its action-type, which we name with a verb or verb phrase.
Each video frame listed for a segment contributes one annotation record.
At the time we prepared the \emph{40M} dataset, our annotation catalog contained 45 action-types, 16 tasks and 235 observed pairs (Fig.~\ref{fig:coverage}).

Packing a suitcase, for example, can involve grasping, turning or supporting the case.
Conversely, \textit{stabilize/support} appeared in seven tasks, with 2,182,861 records for suitcase packing and 681 for egg cartoning.
Grouping examples by action-type lets us set one sampling rate for \textit{stabilize/support} across tasks.

\begin{figure}[!t]
\centering
\begin{tikzpicture}[x=1bp,y=-1bp,inner sep=0pt,outer sep=0pt,
  every node/.style={font=\sffamily\small,text=catalogInk},
  heading/.style={font=\sffamily\bfseries\fontsize{9.5}{10.5}\selectfont,
                  text=catalogLabel,align=center},
  note/.style={font=\sffamily\fontsize{9}{10}\selectfont,text=catalogMuted},
  value/.style={text height=6.9bp,text depth=1.6bp}]
\begin{scope}[draw=heat4,line width=.85bp,line join=round,line cap=round]
  \draw[fill=heat1] (10,10) -- (16,7) -- (22,10) -- (16,13) -- cycle;
  \draw (10,13) -- (16,16) -- (22,13) (10,16) -- (16,19) -- (22,16);
\end{scope}
\node[anchor=west,text=catalogLabel] at (28,13) {\bfseries Full catalog};
\newcommand{\catalogstat}[3]{\node[anchor=base] at (#1,16) {{\bfseries\fontsize{12}{13}\selectfont #2}\enspace
    {\color{catalogMuted}\fontsize{9.5}{10}\selectfont #3}};}
\catalogstat{157}{45}{action-types}
\catalogstat{265}{16}{tasks}
\catalogstat{381}{235}{observed pairs}
\foreach \x in {94,220,310} \draw[catalogRule,line width=.5bp] (\x,7) -- (\x,19);
\fill[catalogHead] (0,26) rectangle (453,53);
\foreach \y in {26,53,161} \draw[catalogRule,line width=.45bp] (0,\y) -- (453,\y);
\foreach \y in {71,89,107,125,143} \draw[catalogRule!60,line width=.35bp] (0,\y) -- (453,\y);
\node[heading,anchor=west] at (10,39.5) {Action-type \textcolor{catalogMuted}{/} Task};
\node[heading] at (128,39.5) {Spice-bottle\\organization};
\node[heading] at (199,39.5) {Tabletop\\tidying};
\node[heading] at (270,39.5) {Cloth\\manipulation};
\node[heading] at (341,39.5) {Suitcase\\packing};
\node[heading] at (412,39.5) {Egg\\cartoning};
\newcommand{\catalogrow}[3]{\node[heading,value,anchor=west] at (10,#1) {#2};
  \foreach \tone/\nrows [count=\col from 0] in {#3}{\begin{scope}[shift={({128+71*\col},#1)}]
      \ifnum\tone=0
        \node[value,text=catalogMuted!70] at (0,0) {---};
      \else
        \fill[heat\tone,rounded corners=2.4bp] (-33.8,-7.7) rectangle (33.8,7.7);
        \node[value] at (0,0) {\ifnum\tone>3\relax\color{white}\fi\nrows};
      \fi
    \end{scope}}}
\catalogrow{62}{Grasp}{5/{317,446},4/{96,567},5/{238,651},5/{1,126,054},5/{601,409}}
\catalogrow{80}{Place}{5/{444,955},5/{712,262},5/{893,235},5/{451,596},4/{21,627}}
\catalogrow{98}{Close lid}{5/{211,741},5/{171,209},1/15,3/{2,633},3/481}
\catalogrow{116}{Stabilize/Support}{0/0,0/0,0/0,5/{2,182,861},3/681}
\catalogrow{134}{Wipe}{0/0,0/0,4/{22,993},0/0,0/0}
\catalogrow{152}{Fold}{0/0,0/0,3/{1,699},0/0,0/0}
\node[note,anchor=west] at (10,170.5) {Annotation records per pair (log scale)};
\node[note,anchor=east] at (326,170.5) {Fewer};
\foreach \tone [count=\i from 0] in {1,...,5}
  \fill[heat\tone,rounded corners=1.4bp] ({332+17*\i},167.4) rectangle ++(15,6.2);
\node[note,anchor=west] at (421,170.5) {More};
\draw[catalogRule,line width=.5bp,rounded corners=5bp] (0,0) rectangle (453,180);
\end{tikzpicture}
\caption{Selected entries from our annotation catalog as it stood when we prepared the 40M dataset.
Task definitions, action-type definitions and counts all refer to that snapshot.
Each cell counts annotation records, including repeated entries for the same frame.
A dash denotes an unobserved pair.}\label{fig:coverage}
\end{figure}

\subsection{Release data}\label{sec:release-data}
Our \emph{40M} dataset comprises 356.01 hours of teleoperation on the Astribot S1, covering 16 tasks and 52 fine-grained instructions.
We selected 15 of the 45 action-types in the catalog for post-training (Table~\ref{tab:actions}).
Of the 39.7 million annotation records for these 15 action-types, 58.01\% were labeled \textit{grasp} or \textit{place}.
Together, \textit{stand upright} and \textit{widen bag opening} accounted for 213,349 records (0.54\%).
The training configuration lists the dataset size as 38M.
The earlier \emph{20M} experiment used 11 tasks and 18 action-types.

\subsection{A bandit over action-types}\label{sec:bandit}
For each action-type $i=1,\ldots,K$, let $\pi_i$ denote its share of the original training mixture.
Fixed-mixture SFT samples with these probabilities throughout training.
With adaptive sampling, the policy first trains on the original mixture.
We then evaluate the policy on held-out examples of each action-type to obtain a reference loss $B_i$ and retain the original mixture for the first training window.

At the end of window $k$, let $F_{i,k}$ be the fraction of examples actually drawn from action-type $i$ and $L_{i,k}$ its current probe loss, with $L_{i,-1}=B_i$.
We compute two quantities,
\begin{equation}
 A_{i,k}=\frac{L_{i,k-1}-L_{i,k}}{B_i\,\max(F_{i,k},f_{\min})^{\alpha}},
 \qquad X_{i,k}=\frac{L_{i,k}}{B_i}.\label{eq:gain}
\end{equation}
$A_{i,k}$ measures the recent drop in loss, adjusted for how often we sampled action-type $i$.
The exponent $0\leq\alpha\leq1$ sets the strength of the adjustment and $f_{\min}>0$ limits its size for rare action-types.
$X_{i,k}$ is the fraction of the reference loss remaining for action-type $i$.
If the loss rises for a previously learned action-type, its remaining-loss term increases even as its recent gain becomes negative.

Let $\bar A_k$ and $\bar X_k$ denote the unweighted means over action-types.
Starting from $s_{i,0}=0$, we update all scores together,
\begin{equation}
 s_{i,k+1}=\gamma s_{i,k}
 +\frac{\eta_k}{\rho}\left[(1-w_k)(A_{i,k}-\bar A_k)
                  + w_k(X_{i,k}-\bar X_k)\right].\label{eq:score}
\end{equation}
Here $\gamma$ discounts past feedback and $\eta_k/\rho$ sets the update scale.
A larger $w_k$ gives more weight to action-types with less progress since warmup.
Smaller values give more weight to recent gains per unit of sampling effort.
We obtain the next mixture by scaling Boltzmann weights~\cite{sutton} by the prior over action-types and reserving a uniform share for exploration,
\begin{equation}
 P_{i,k+1}=(1-\epsilon)\frac{\pi_i\exp(s_{i,k+1}/T)}
  {\sum_{j=1}^{K}\pi_j\exp(s_{j,k+1}/T)}+\frac{\epsilon}{K}.
 \label{eq:mixture}
\end{equation}
The temperature $T$ controls the sensitivity to score differences.
Each action-type has a target sampling probability of at least $\epsilon/K$.
These probabilities stay fixed for one window.
All probes evaluate the same policy, so a change in \textit{grasp} loss may reflect transfer from other action-types.

\begin{figure}[p]
  \centering
  \includegraphics[width=\linewidth]{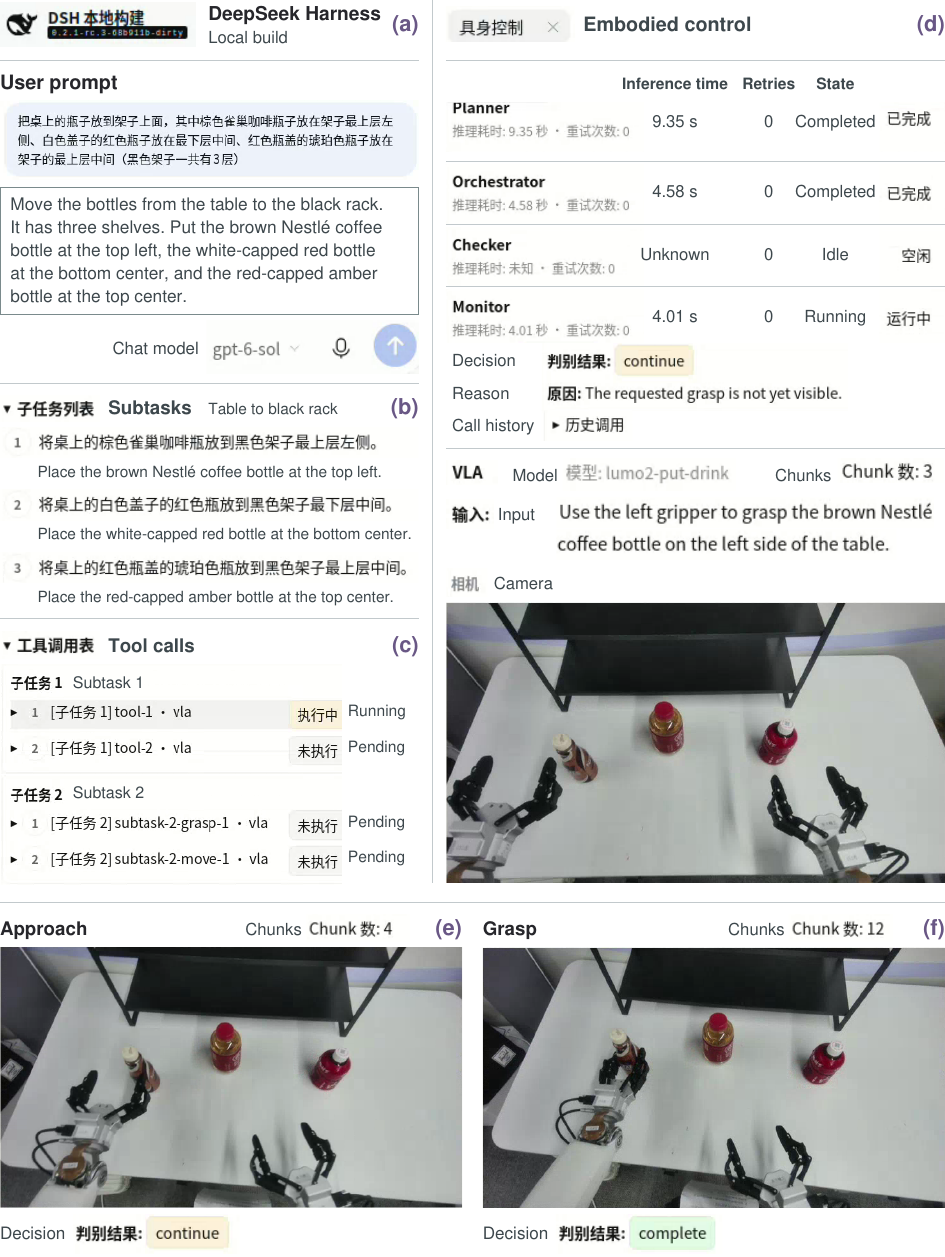}
  \caption{DeepSeek Harness (DSH) in auto mode as the S1 shelves three bottles.
  The box in (a) translates the user prompt and the margin labels translate the Chinese fields.
  The planner assigns one subtask per bottle in (b).
  In (c), three calls are already queued while the first is running.
  Panel (d) shows the grasp instruction.
  The VLA has issued four action chunks in (e) and twelve in (f) for the same grasp instruction.
  Section~\ref{sec:planner} reports the separate nine-object evaluation.}\label{fig:harness-gui}
\end{figure}
\clearpage

\subsection{Optimization}\label{sec:optimization}
We post-train Lumo-2 on the 40M dataset to obtain Lumo-2-PT (Fixed) and Lumo-2-PT (Bandit).
Both runs update the backbone and autoregressive action head of the same modified checkpoint.
We run both experiments in RLinf~\cite{rlinf} with PyTorch's Fully Sharded Data Parallel (FSDP)~\cite{fsdp} as the distributed training backend.
We use AdamW with weight decay 0.1, a cosine learning-rate schedule from $10^{-5}$ to $10^{-7}$, a global batch of 3,840 and 20,026 updates on 96 H100 GPUs.
For adaptive sampling, warmup lasts 1,000 updates.
We then use 500-update windows, $\epsilon=0.05$, and a relative-progress weight $w_k$ that decreases from 0.75 to 0.10.
We post-train \piHalf{} to obtain \piHalf{}-SFT using the same 40M dataset, action-type assignments and 38 bandit updates as for Lumo-2-PT (Bandit).
For \piHalf{}-SFT, we train the backbone and action expert with a global batch of 3,072 and 658 steps per window.

\subsection{A harness for language-guided execution}\label{sec:robot-harness}
Our plugins for DeepSeek Harness (DSH)~\cite{dsh} let us switch between two modes.
In \emph{manual mode}, a human supplies a fixed sequence of instructions (Sec.~\ref{sec:coaching}).
In \emph{auto mode}, a \emph{planner} divides the user's goal into subtasks (Sec.~\ref{sec:planner}).
For the request in Fig.~\ref{fig:harness-gui}(a), it assigns one subtask per bottle (b).
One subtask can take several VLA calls, each with its own instruction.
For example, one call asks the VLA to grasp the coffee bottle and another to place it on the top shelf.

Without an \emph{orchestrator}, the planner uses the outcome of each call to generate the next instruction.
When enabled, the orchestrator prepares a sequence of instructions for each subtask in advance.
The harness queues the calls and sends them to the VLA one at a time.
In Fig.~\ref{fig:harness-gui}(c), the calls for the second bottle are already queued as the robot grasps the first.

As the \emph{executor}, the VLA predicts successive action chunks from the current instruction (Fig.~\ref{fig:harness-gui}(d)) and fresh observations.
The shared runtime streams actions through the S1 SDK and also supports motion primitives in auto mode.
An optional \emph{monitor} checks camera images for progress, completion or abnormal motion during each VLA call.
It reports \texttt{continue} as the left gripper approaches the bottle in Fig.~\ref{fig:harness-gui}(e) and \texttt{complete} once it holds the bottle in (f).

\subsection{The Astribot S1 simulator}\label{sec:s1-simulator}
We use the S1 simulator to test one movement at a time, following the definition in Sec.~\ref{sec:annotation}.
Consider the instruction ``Use the left gripper to put the held eggplant into the basket on the right side of the tabletop.''
The word \emph{held} specifies the initial condition for this movement.
In a grasp trial, the eggplant lies on the table and the gripper is empty.
In a placement trial, the left gripper already holds the eggplant.
Initializing the two trials separately lets us evaluate placement even if the policy fails to grasp the object.

We reproduce two scenes from our S1 demonstrations, one for shelving drinks and the other for sorting fruit and toys.
We reconstruct each object from photographs and scale the textured mesh to match the measured dimensions.
The scale matters even for a simple grasp.
In an early test, the reconstructed orange was too large to fit between the fully open fingers of the gripper.
We render the textured mesh and use a simpler one to compute contacts in MuJoCo~\cite{mujoco}.
We probe both surfaces with spheres of radii 0.5, 1 and 2\,mm to check for spurious or missed contacts.

The VLA predicts an action chunk from the instruction, the robot state and images from the head and both wrist cameras.
The simulator accepts only chunks tagged with the latest observation number.
The inverse kinematics solver in the S1 SDK converts the predicted wrist and torso poses to joint angles.
We control the gripper openings separately.
After MuJoCo advances the simulation, we feed the new state and images back to the VLA.
We record each trial and score it automatically using a task-specific criterion (Sec.~\ref{sec:simulation}).

\section{Experiments}\label{sec:experiments}
In the experiments, we intend to address the following questions:

\begin{samepage}
\begin{enumerate}
  \setlength{\itemsep}{1pt}\setlength{\parskip}{0pt}
  \item How does the bandit adaptive sampling affect held-out loss and physical execution across action-types, including those with few examples?
  \item How does post-training affect single-instruction success on the Astribot S1 and in the S1 simulator?
  \item How well does the VLA follow the fine-grained language instruction? I.e., does the policy use the requested left or right hand, select the correct object and place it exactly where instructed?
  \item How well does the VLA work with a state-of-the-art LLM planner? I.e., given only a task-level goal, can a planner choose and sequence these movements through the same language interface of the VLA?
\end{enumerate}
\end{samepage}

\subsection{Bandit adaptive sampling across action-types}\label{sec:bandit-evaluation}
We compare \textit{bandit} and \textit{fixed} sampling on the 20M and 40M datasets described in Sec.~\ref{sec:release-data}.

The 20M dataset covers 18 action-types.
At about 10,790 updates, aggregate validation loss is 0.8738 with fixed sampling and 0.7399 with the bandit, a 15.3\% reduction.

For Lumo-2-PT, we compute the mean and variance of validation loss across 15 equally weighted action-types.
Both are lower with the bandit at all four checkpoints in Fig.~\ref{fig:loss}.
At update 20,026, the mean drops from 0.9395 to 0.8551 and the variance from 0.0216 to 0.0112.

\begin{figure}[p]
\begingroup
\resizebox{\linewidth}{!}{\begin{tikzpicture}[
  font=\sffamily\scriptsize,
  every node/.style={inner sep=1.5pt},
  plot title/.style={anchor=west,font=\sffamily\small\bfseries},
  grid line/.style={draw=mixGrid,line width=.35pt},
  axis line/.style={draw=mixAxis,line width=.45pt},
  fixed curve/.style={draw=mixFixed,dashed,line width=1pt},
  bandit curve/.style={draw=mixBandit,line width=1.15pt},
  result/.style={anchor=west,font=\sffamily\scriptsize\bfseries}]
\newcommand{\mixXTicks}[1]{\foreach \step/\labeltext in {5/5,10/10,15/15,20.026/20.026}{\draw[axis line] (\step,#1) -- ++(0,-2pt);
    \node[anchor=north] at ([yshift=-2pt]\step,#1) {\labeltext};}}
\newcommand{\mixFixedPoint}[2]{\node[draw=mixFixed,fill=white,rectangle,minimum size=4.0pt,
        inner sep=0pt,line width=.8pt] at (#1,#2) {};}
\newcommand{\mixBanditPoint}[2]{\fill[mixBandit] (#1,#2) circle[radius=2.0pt];}
\node[plot title] at (-0.02,3.04) {Mean validation loss};
\begin{scope}[x=.318cm,y=2.93cm]
\begin{scope}[shift={(-5,-.8)}]
  \foreach \val in {0.8,1.0,1.2,1.4,1.6}{\draw[grid line] (5,\val) -- (20.026,\val);
    \node[anchor=east] at ([xshift=-2pt]5,\val) {\val};}
  \draw[axis line] (5,1.68) -- (5,.8) -- (20.026,.8);
  \mixXTicks{.8}
  \draw[fixed curve] (5,1.6370) -- (10,1.2984) -- (15,1.0436) -- (20.026,.9395);
  \draw[bandit curve] (5,1.5407) -- (10,1.2020) -- (15,.9512) -- (20.026,.8551);
  \foreach \xval/\yval in {5/1.6370,10/1.2984,15/1.0436,20.026/.9395}
    {\mixFixedPoint{\xval}{\yval}}
  \foreach \xval/\yval in {5/1.5407,10/1.2020,15/.9512,20.026/.8551}
    {\mixBanditPoint{\xval}{\yval}}
  \node[result,text=orangeInk] at ([xshift=2pt,yshift=1.5pt]20.026,.9395) {0.9395};
  \node[result,text=blueInk] at ([xshift=2pt,yshift=-1.5pt]20.026,.8551) {0.8551};
\end{scope}
\end{scope}
\begin{scope}[shift={(7.22,0)}]
\node[plot title] at (-0.02,3.04) {Variance across action-types};
\begin{scope}[x=.318cm,y=117.2cm]
\begin{scope}[shift={(-5,-.010)}]
  \foreach \val/\labeltext in {.010/0.010,.015/0.015,.020/0.020,.025/0.025,.030/0.030}{\draw[grid line] (5,\val) -- (20.026,\val);
    \node[anchor=east] at ([xshift=-2pt]5,\val) {\labeltext};}
  \draw[axis line] (5,.032) -- (5,.010) -- (20.026,.010);
  \mixXTicks{.010}
  \draw[fixed curve] (5,.0308) -- (10,.0247) -- (15,.0220) -- (20.026,.0216);
  \draw[bandit curve] (5,.0288) -- (10,.0191) -- (15,.0138) -- (20.026,.0112);
  \foreach \xval/\yval in {5/.0308,10/.0247,15/.0220,20.026/.0216}
    {\mixFixedPoint{\xval}{\yval}}
  \foreach \xval/\yval in {5/.0288,10/.0191,15/.0138,20.026/.0112}
    {\mixBanditPoint{\xval}{\yval}}
  \node[result,text=orangeInk] at ([xshift=2pt]20.026,.0216) {0.0216};
  \node[result,text=blueInk] at ([xshift=2pt]20.026,.0112) {0.0112};
\end{scope}
\end{scope}
\end{scope}
\node at (6.08,-.61) {Optimizer updates (thousands)};
\draw[fixed curve] (2.41,-1.11) -- (3.01,-1.11);
\mixFixedPoint{2.71}{-1.11}
\node[anchor=west] at (3.08,-1.11) {Lumo-2-PT (Fixed)};
\draw[bandit curve] (6.7,-1.11) -- (7.3,-1.11);
\mixBanditPoint{7}{-1.11}
\node[anchor=west] at (7.37,-1.11) {Lumo-2-PT (Bandit)};
\draw[axis line] (-.53,-1.45) -- (12.87,-1.45);
\node[plot title] at (-.53,-1.85) {Validation loss by action-type};
\node[anchor=east,text=mixAxis] at (12.87,-1.85)
  {$\Delta$ at 20k updates = Bandit $-$ Fixed};
\newcommand{\actionLoss}[6]{\begin{scope}[shift={({4.45*#1},{-4.01-2.03*#2})}]
    \node[anchor=west,inner sep=0pt,font=\sffamily\bfseries\footnotesize] at (0,1.59) {#3};
    \node[anchor=east,inner sep=0pt,text=mixAxis] at (3.88,1.59) {$#4$};
    \begin{scope}[x=.258cm,y=.94cm]
      \begin{scope}[shift={(-5,-.6)}]
        \foreach \v in {0.6,1.0,1.5,2.0}{\draw[grid line] (5,\v) -- (20,\v);
          \ifnum#1=0 \node[anchor=east,text=mixAxis] at ([xshift=-1.5pt]5,\v) {\v};\fi}
        \foreach \s in {5,10,15,20}{\draw[grid line] (\s,.6) -- (\s,2);
          \ifnum#2=4 \node[anchor=north,text=mixAxis] at ([yshift=-1pt]\s,.6) {\s};\fi}
        \draw[axis line] (5,2) -- (5,.6) -- (20,.6);
        \draw[fixed curve] plot[mark=square*,mark size=1.65pt,
          mark options={solid,fill=white,line width=.7pt}] coordinates {#5};
        \draw[bandit curve] plot[mark=*,mark size=1.45pt,
          mark options={solid,fill=mixBandit,line width=.45pt}] coordinates {#6};
      \end{scope}
    \end{scope}
  \end{scope}}
\actionLoss{0}{0}{Stand upright}{-0.26}{(5,1.547) (10,1.259) (15,1.037) (20,0.946)}{(5,1.284) (10,0.974) (15,0.754) (20,0.687)}
\actionLoss{1}{0}{Close divider}{-0.23}{(5,1.940) (10,1.568) (15,1.289) (20,1.177)}{(5,1.685) (10,1.305) (15,1.056) (20,0.949)}
\actionLoss{2}{0}{Adjust pose}{-0.21}{(5,1.881) (10,1.535) (15,1.271) (20,1.166)}{(5,1.689) (10,1.316) (15,1.059) (20,0.955)}
\actionLoss{0}{1}{Widen bag opening}{-0.21}{(5,1.599) (10,1.271) (15,1.023) (20,0.926)}{(5,1.323) (10,1.011) (15,0.793) (20,0.717)}
\actionLoss{1}{1}{Turn}{-0.20}{(5,1.994) (10,1.625) (15,1.342) (20,1.227)}{(5,1.891) (10,1.453) (15,1.144) (20,1.029)}
\actionLoss{2}{1}{Close case}{-0.18}{(5,1.760) (10,1.390) (15,1.108) (20,0.990)}{(5,1.572) (10,1.156) (15,0.912) (20,0.806)}
\actionLoss{0}{2}{Close lid}{-0.11}{(5,1.519) (10,1.206) (15,0.974) (20,0.877)}{(5,1.352) (10,1.058) (15,0.846) (20,0.769)}
\actionLoss{1}{2}{Move held object}{-0.09}{(5,1.609) (10,1.296) (15,1.062) (20,0.968)}{(5,1.568) (10,1.236) (15,0.970) (20,0.882)}
\actionLoss{2}{2}{Cap a pen}{-0.07}{(5,1.362) (10,1.077) (15,0.852) (20,0.754)}{(5,1.290) (10,1.005) (15,0.768) (20,0.680)}
\actionLoss{0}{3}{Lift}{-0.06}{(5,1.517) (10,1.205) (15,0.972) (20,0.876)}{(5,1.476) (10,1.160) (15,0.908) (20,0.815)}
\actionLoss{1}{3}{Retract}{-0.03}{(5,1.421) (10,1.147) (15,0.937) (20,0.850)}{(5,1.430) (10,1.139) (15,0.903) (20,0.816)}
\actionLoss{2}{3}{Grasp}{+0.02}{(5,1.610) (10,1.285) (15,1.042) (20,0.943)}{(5,1.644) (10,1.305) (15,1.061) (20,0.963)}
\actionLoss{0}{4}{Place}{+0.03}{(5,1.607) (10,1.271) (15,1.018) (20,0.915)}{(5,1.639) (10,1.289) (15,1.041) (20,0.943)}
\actionLoss{1}{4}{Stabilize/Support}{+0.16}{(5,1.570) (10,1.148) (15,0.843) (20,0.720)}{(5,1.608) (10,1.284) (15,1.000) (20,0.882)}
\actionLoss{2}{4}{Operate zipper}{+0.18}{(5,1.607) (10,1.190) (15,0.885) (20,0.763)}{(5,1.650) (10,1.334) (15,1.055) (20,0.940)}
\node at (6.4,-12.85) {Optimizer updates (thousands)};
\end{tikzpicture}}
\endgroup
\caption{Validation loss for Lumo-2-PT on the 40M dataset.
The top row shows the mean and population variance across 15 equally weighted action-types through update 20,026.
The lower panels share a common scale and show approximate losses digitized from the evaluation plots at 5k, 10k, 15k and 20k updates.
We order the action-types by the loss difference at 20k, with the largest reductions first.}\label{fig:loss}
\end{figure}

Eleven action-types have lower final losses with adaptive sampling.
The \textit{grasp} and \textit{place} losses remain close to their fixed-mixture values, while those for \textit{stabilize/support} and \textit{operate zipper} are higher.
At 5,000 updates, both reward terms were below average for the latter two action-types.
Their sampling shares began to recover after 10,000 updates.

\begin{minipage}{\linewidth}
\captionof{table}{S1 results for Lumo-2-PT by action-type.
We compute each share over the 39,717,009 annotation records for the 15 action-types used in 40M.
Counts give successes in five trials.
The prop for \textit{close lid} was unavailable.
Zipper trials ran asynchronously.}\label{tab:actions}
\centering\small\setlength{\tabcolsep}{4pt}
\begin{tabular}{lrrr@{\hspace{12pt}}lrrr}
\headband{21}\toprule
Action-type & Share & \textcolor{orangeInk}{Fixed} & \textcolor{blueInk}{Bandit} & Action-type & Share & \textcolor{orangeInk}{Fixed} & \textcolor{blueInk}{Bandit} \\
\midrule
Grasp & 30.52\% &5&5 & Turn &2.80\%&5&5\\
Place &27.49\%&5&5 & Cap a pen &2.68\%&0&0\\
Retract &9.13\%&5&5 & Adjust pose &1.14\%&3&4\\
Operate zipper &7.88\%&2&3 & Close case &1.06\%&5&5\\
Stabilize/Support &7.04\%&4&5 & Close lid &0.97\%&---&---\\
Move held object &4.16\%&5&5 & Close divider &0.52\%&5&5\\
Lift &4.08\%&4&4 & Stand upright &0.27\%&3&4\\
 & & & & Widen bag opening &0.26\%&4&5\\
\bottomrule
\end{tabular}
\end{minipage}

For the S1 test (Table~\ref{tab:actions}), we chose one instruction for each of the 15 action-types used for sampling.
We rearranged the objects to create held-out instances of the corresponding tasks.
We tested both variants of Lumo-2-PT five times on each of the 14 instructions for which we had the required props.
For \textit{grasp}, the instruction was ``Use the left gripper to grasp the body of the white-capped red-label drink bottle on the tabletop.''

The bandit raised the success rate from 78.6\% (55/70) to 85.7\% (60/70).
Five action-types gained one success each, including standing the backpack upright (3/5 to 4/5) and widening its opening (4/5 to 5/5).
Both policies scored 5/5 on the bottle grasp and 0/5 on capping the pen.

\subsection{Task success rate in real-world test}\label{sec:real}
On the Astribot S1, we test 14 commands from five task families, five times each.
Grasping a bottle and placing the held bottle each count as one instruction (Table~\ref{tab:real}).
Some commands also appear in the test balanced across action-types.
Here the \textit{grasp} action-type occurs in several task families and carries more weight in the total.

\begin{minipage}{\linewidth}
\captionof{table}{Successes by task family on the Astribot S1.
Each trial tests one instruction.
Each model column gives the number of successes and the corresponding success rate.}\label{tab:real}
\centering\small\setlength{\tabcolsep}{3pt}
\begin{tabular*}{\linewidth}{@{\extracolsep{\fill}\hspace{4pt}}lrrrrr@{\hspace{4pt}}}
\headband{41}\toprule
& & \multicolumn{2}{c}{Lumo-2-PT} & \piHalf{}-SFT & Lumo-2\\
\cmidrule(lr){3-4}
Task family & \#Trials & \textcolor{orangeInk}{Fixed} & \textcolor{blueInk}{Bandit} & \textcolor{blueInk}{Bandit} & Pretrained\\
\midrule
Shelve a drink          & 10 & 10 (100.0\%) & 10 (100.0\%) & 10 (100.0\%) & 5 (50.0\%)\\
Sort fruit and toys     & 10 & 10 (100.0\%) & 10 (100.0\%) & 10 (100.0\%) & 5 (50.0\%)\\
Pick up tabletop items  & 20 & 11 (55.0\%)  & 11 (55.0\%)  &  9 (45.0\%)  & 2 (10.0\%)\\
Pack a backpack         & 15 &  8 (53.3\%)  &  9 (60.0\%)  &  8 (53.3\%)  & 0 (0.0\%)\\
Pack a suitcase         & 15 & 11 (73.3\%)  & 11 (73.3\%)  &  4 (26.7\%)  & 0 (0.0\%)\\
\totalband{20.85}\midrule
Total (success rate in \%) & 70 & 50 (71.4\%) & 51 (72.9\%) & 41 (58.6\%) & 12 (17.1\%)\\
\bottomrule
\end{tabular*}
\end{minipage}

Lumo-2-PT succeeds in 50 of 70 trials with fixed sampling and 51 with the bandit, compared with 41 for \piHalf{}-SFT and 12 for Lumo-2.
Lumo-2 completes all ten bottle and eggplant grasps but fails all ten placements.
Both Lumo-2-PT variants complete all twenty trials.
Each grasps the tissue with the requested hand in three of five trials, but neither lifts it clear of the box.

The bandit gains one success each on standing the backpack upright and pulling the suitcase zipper, and loses one on grasping the suitcase handle (3/5 versus 4/5).
Hardware tests use synchronous execution by default.
For the suitcase zipper the totals use asynchronous execution (3/5 bandit, 2/5 fixed).
In synchronous mode both score 0/5.

Lumo-2-PT (Bandit) grasps the white-capped bottle in all five single-instruction trials.
In a longer shelving demonstration (Fig.~\ref{fig:bottle}), its first attempt pushes the bottle aside.
A later command asks the other hand to grasp the same bottle, this time successfully.

\begin{figure}[htbp]
\filmstrip{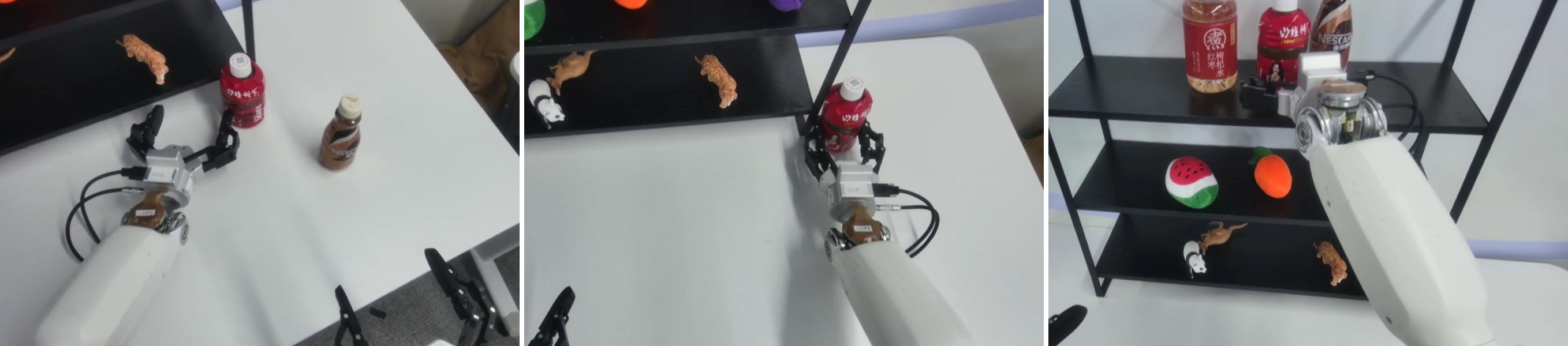}{5:14 \enspace Left-hand attempt}{6:28 \enspace Right-hand grasp}{6:42 \enspace Top-shelf placement}
\caption{Two commands for the same bottle in a separate S1 demonstration with \mbox{Lumo-2-PT (Bandit)}.
The left gripper displaces the bottle and retracts empty.
After an intervening transfer, the right gripper grasps the bottle and places it upright.
Table~\ref{tab:real} reports trials conducted from the single-instruction setups.}\label{fig:bottle}
\end{figure}
\clearpage

\subsection{Task success rate in simulator test}\label{sec:simulation}
In each of the two scenes in Sec.~\ref{sec:s1-simulator}, we test one grasp instruction and one placement instruction, both for the left gripper.
We run ten trials per model for each instruction (Table~\ref{tab:sim}).
\mbox{Lumo-2-PT (Bandit)} succeeds in 33 of 40 trials (82.5\%), compared with 30 of 40 (75.0\%) for pretrained Lumo-2.
Both models succeed on all 20 grasp trials.
Lumo-2-PT completes five more bottle placements and two fewer eggplant placements than pretrained Lumo-2.

\begin{minipage}{\linewidth}
\captionof{table}{Single-instruction success in the S1 simulator.
Each model column gives the number of successes and the success rate.
Placement trials start with the object in the gripper.}\label{tab:sim}
\centering\small\setlength{\tabcolsep}{3pt}
\begin{tabular*}{\linewidth}{@{\extracolsep{\fill}\hspace{4pt}}lrrr@{\hspace{4pt}}}
\headband{21}\toprule
Instruction & \#Trials & Lumo-2-PT (\textcolor{blueInk}{Bandit}) & Lumo-2 Pretrained\\
\midrule
Grasp bottle by the body                 & 10 & 10 (100.0\%) & 10 (100.0\%)\\
Place bottle at far left of middle shelf & 10 &  5 (50.0\%)  &  0 (0.0\%)\\
Grasp eggplant around the middle         & 10 & 10 (100.0\%) & 10 (100.0\%)\\
Place eggplant in right basket           & 10 &  8 (80.0\%)  & 10 (100.0\%)\\
\totalband{20.85}\midrule
Total (success rate in \%)               & 40 & 33 (82.5\%)  & 30 (75.0\%)\\
\bottomrule
\end{tabular*}
\end{minipage}

Pretrained Lumo-2 holds the bottle too low to clear the shelf.
With Lumo-2-PT (Bandit), the eggplant sometimes lands outside the basket.
In the eggplant placement trials with pretrained Lumo-2, only the right basket is visible in the initial view from the head camera.
The score of 10/10 thus leaves open how often the policy would choose the right basket if both were initially in view.

Figure~\ref{fig:sim} illustrates two placement failures in a separate pilot study.
Even when the bottle reaches the shelf, it can tip over near the edge.
In the sorting scene, the gripper carries the eggplant to the correct basket but the handle gets in the way.

\begin{figure}[htbp]
\filmstrip{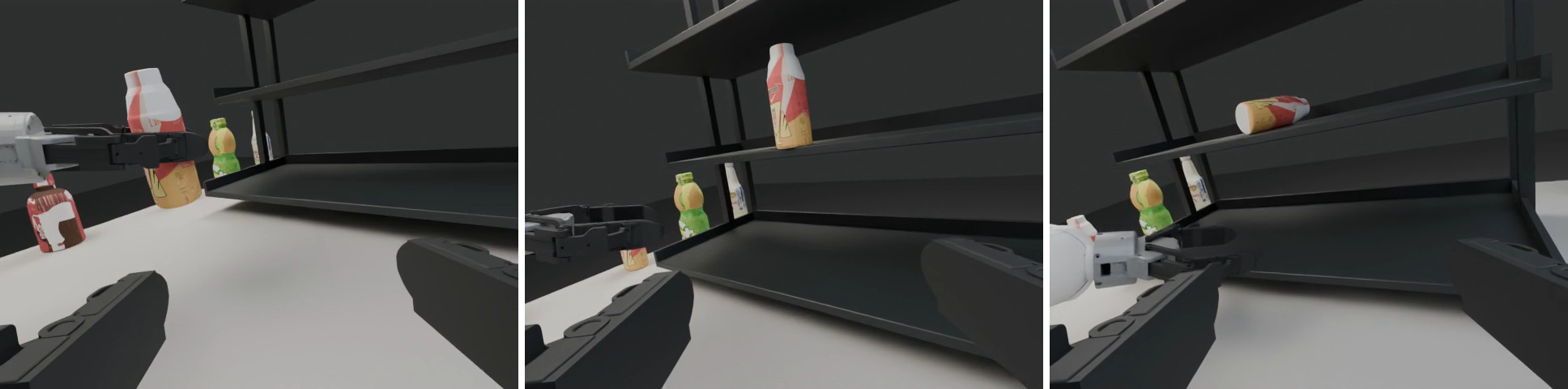}{Held at start}{Upright after release}{Tipped after release}
\vspace{5pt}
\filmstrip{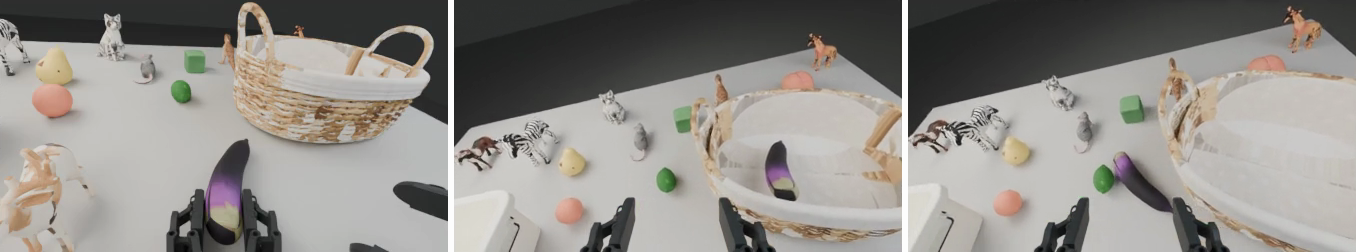}{Held at start}{Inside the basket}{Outside the basket}
\caption{Placement with the left gripper in two simulated scenes.
Each row shows the initial state (left) and the outcomes of a successful and a failed trial of the same instruction (center and right).
The target is the far left of the middle shelf for the bottle (top, right wrist camera at 0 and 24\,s) and the right basket for the eggplant (bottom, left wrist camera at 0 and 10\,s).
Both rows come from a pilot study with bandit sampling on 20M.
The pilot used a different bottle, and none of its trials are included in Table~\ref{tab:sim}.}\label{fig:sim}
\end{figure}
\clearpage

\subsection{Following fine-grained instructions with language coaching}\label{sec:coaching}
In manual mode, we compare Lumo-2-PT (Bandit), \piHalf{}-SFT (Bandit) and pretrained \mbox{Lumo-2} using a fixed sequence of human-written instructions for each task.
We score how closely each policy follows the instructions at each step.
All three coaching setups use a 75\,cm table, with its near edge 30\,cm from the center of the robot base.
Execution is asynchronous~by~default.

\textbf{Shelf tasks.}
One script covers five drinks and the other covers six drinks and three figurines.
Each transfer takes two commands, one to grasp and one to place.
We arrange six placement commands from the scripts by their destinations on the rack.

\begin{minipage}{\linewidth}
\small
\newcommand{\shelfhead}[1]{{\sffamily\bfseries\textcolor{blueInk}{#1}}}
\setlength{\tabcolsep}{4pt}
\setlength{\aboverulesep}{5pt}
\setlength{\belowrulesep}{5pt}
\renewcommand{\arraystretch}{1.08}
\begin{tabular*}{\linewidth}{@{\extracolsep{\fill}\hspace{4pt}}l*{2}{>{\raggedright\arraybackslash}m{.43\linewidth}}@{\hspace{4pt}}}
\headband{24.5}\toprule
\shelfhead{Shelf} & \shelfhead{Left side} & \shelfhead{Right side}\\
\midrule
\shelfhead{Top} &
Use the \shelfcue{left gripper} to place the held\newline small brown bottle on the \shelfcue{left side} of the\newline \shelfcue{top layer} of the black storage rack. &
Use the \shelfcue{left gripper} to place the held\newline small brown bottle on the \shelfcue{right side} of the\newline \shelfcue{top layer} of the black storage rack.\\
\cmidrule{2-3}
\shelfhead{Middle} &
Use the \shelfcue{left gripper} to place the held\newline black can on the \shelfcue{left side} of the\newline \shelfcue{middle layer} of the black storage rack. &
Use the \shelfcue{left gripper} to place the held\newline black can on the \shelfcue{right side} of the\newline \shelfcue{middle layer} of the black storage rack.\\
\cmidrule{2-3}
\shelfhead{Bottom} &
Use the \shelfcue{left gripper} to place the held\newline strawberry figurine on the \shelfcue{left side} of the\newline \shelfcue{bottom layer} of the black storage rack. &
Use the \shelfcue{right gripper} to place the held\newline eggplant figurine on the \shelfcue{right side} of the\newline \shelfcue{bottom layer} of the black storage rack.\\
\bottomrule
\end{tabular*}
\end{minipage}

Consider the black can in the middle row.
The five-drink script asks the left gripper to place it on the right (Fig.~\ref{fig:language-interface}).
The mixed script changes just one word, \emph{right} to \emph{left}, leaving the gripper and shelf unchanged.
It also assigns the two figurines in the bottom row to different grippers.
The training data include demonstrations of shelving drinks and handling figurines, but none of placing figurines on the rack.

Each transfer can earn six points for grasping, identifying and placing the object.
A direct grasp with the requested hand earns two points, a grasp after a retry or with the wrong hand earns one, and failure earns zero.
Identifying the correct object adds one.
Correct placement earns three.
A single collision, wrong tier or lateral error earns two, a tipped object earns one, and a fall or any two placement faults earn zero.

\textbf{Backpack.}
The plan alternates the roles of the two arms (Fig.~\ref{fig:packing}).
For the first three objects, the right gripper inserts the object while the left holds the bag open.
After retraction, the arms exchange roles for the remaining three.
Placing an object inside earns three placement points with the required support and two without it.
A miss earns zero.
The six transfers account for 36 points, retraction for one, and zipper closure for three.

\begin{figure}[htbp]
\filmstrip{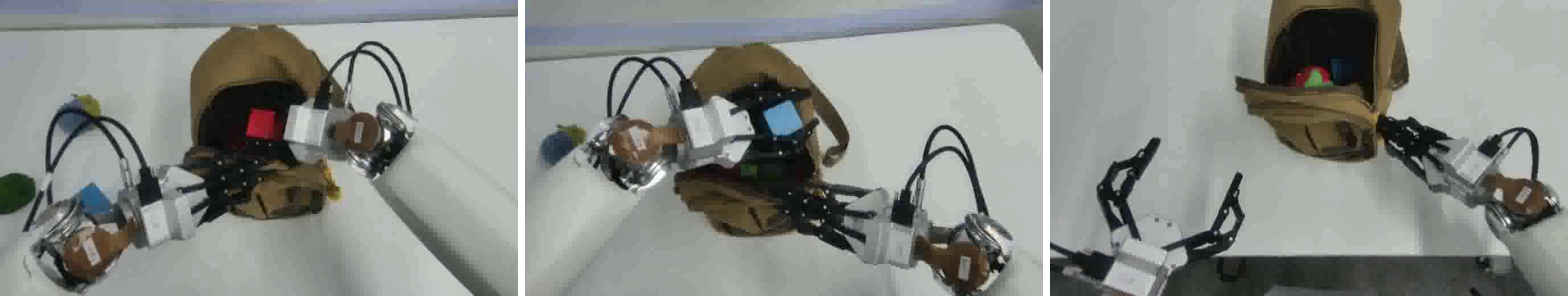}{1:38 \enspace Right hand inserts}{2:42 \enspace Left hand inserts}{4:18 \enspace Zipper attempt}
\caption{Language coaching with Lumo-2-PT (Bandit) on the S1.
The script assigns the red cube to the right gripper and the blue cube to the left, asking the other hand to support the rim each time.
In this run the policy packed the objects but failed to close the zipper, earning 35/40 points.}\label{fig:packing}
\end{figure}

\begin{minipage}{\linewidth}
\captionof{table}{Language-coaching scores in manual mode.
For each task, we round the mean of the scored runs to the nearest whole percent of the maximum.
We then average the three percentages.}\label{tab:harness}
\centering\fontsize{9.4}{12}\selectfont\setlength{\tabcolsep}{1.8pt}
\begin{tabular*}{\linewidth}{@{\extracolsep{\fill}\hspace{4pt}}lc*{2}{>{\centering\arraybackslash}p{50.5pt}}cccc@{\hspace{4pt}}}
\headband{41}\toprule
& & \multicolumn{2}{c}{Lumo-2-PT (\textcolor{blueInk}{Bandit})} & \multicolumn{2}{c}{\piHalf{}-SFT (\textcolor{blueInk}{Bandit})} & \multicolumn{2}{c@{\hspace{4pt}}}{Lumo-2 Pretrained}\\
\cmidrule(lr){3-4}\cmidrule(lr){5-6}\cmidrule(l){7-8}
Task & Max Score per run & Round 1 & Round 2 & Round 1 & Round 2 & Round 1 & Round 2\\
\midrule
Five drinks          & 30 & 27 & 29 & 24 & 22 & 16 & 9\\
Drinks and figurines & 54 & 49 & 48 & 46 & 45 & 27 & ---\\
Pack six objects     & 40 & 34 & 35 & 27 & 33 & 24 & 18\\
\totalband{33.7}\midrule
\multicolumn{2}{@{\hspace{4pt}}l}{\begin{tabular}{@{}l@{}}\textbf{Normalized Score}\\[-2pt](equal-weighted across tasks, in \%)\end{tabular}} &
\multicolumn{2}{c}{\textbf{89.7\%}} & \multicolumn{2}{c}{\textbf{78.7\%}} & \multicolumn{2}{c@{\hspace{4pt}}}{\textbf{48.0\%}$^{*}$}\\
\bottomrule
\end{tabular*}
\par\smallskip\raggedright\footnotesize $^{*}$The mixed-shelf score for Lumo-2 uses only Round~1 (27/54).
The gripper displaced the rack in Round~2, which ended without a score (---).
\end{minipage}

Lumo-2-PT (Bandit) scores higher than \piHalf{}-SFT (Bandit) in both rounds of all three tasks (Table~\ref{tab:harness}).
In the second mixed-shelf run, Lumo-2-PT missed the requested relative positions of the figurines on the bottom shelf and put the black can on the wrong tier.
It earned 34/40 and 35/40 for packing despite failing to close the zipper in either run.
In the second run, the free hand also failed to support the bag on two transfers.

We attempted each task twice per policy.
After repeated collisions with the top shelf, we omitted the coffee bottle for \piHalf{}-SFT in the second five-drink run and both mixed-shelf runs.
We awarded three points for grasping and identifying that bottle and zero for placing it.

\subsection{VLA as a tool for an LLM task planner}\label{sec:planner}
In Sec.~\ref{sec:coaching}, the operator chose the gripper for each transfer.
Can an LLM plan the transfers given a single goal for the entire rack?
We use the following instruction in A--C (Table~\ref{tab:planner}).
All four boxed prompts are translated from Chinese.

\plannerprompt{goal}{Basic\\instruction}{Move the items on the table to the black three-tier rack.
Put the three drink bottles on the \shelfcue{top shelf}, the three cans on the \shelfcue{middle shelf} and the three plush toys on the \shelfcue{bottom shelf}.
Use only the VLA.
Do not use primitive actions.}

For \mbox{Planner + SDK}, the last two sentences read ``Use only primitive actions.
Do not use the VLA.''
The harness wraps SDK calls for arm motion, gripper opening and closing, and head tilt.

In A, GPT-6.1 Sol generates one instruction at a time and GPT-6.1 Terra monitors execution.
In B, Terra also prepares the calls for each subtask in advance (Sec.~\ref{sec:robot-harness}).
In C, a fixed time limit per call replaces the monitor in A.

In Round~3 of B (Fig.~\ref{fig:planner}), the VLA receives separate instructions to grasp the red can, place it and retract the grippers.
The second reads ``Use the left gripper to place the held red can on the middle layer of the black shelf.''

\begin{figure}[htbp]
\filmstrip{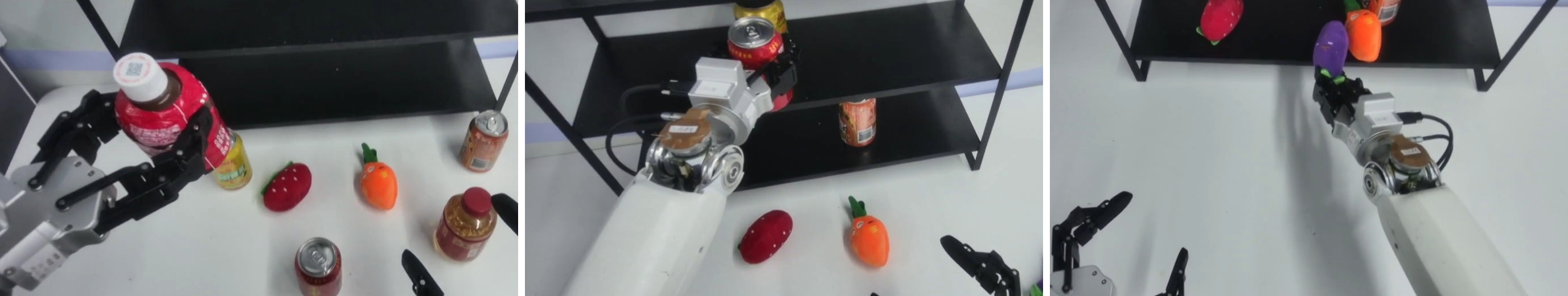}{1:28 \enspace Bottle transfer}{4:54 \enspace Can to middle tier}{6:57 \enspace Toy to bottom tier}
\caption{Round~3 of \mbox{Planner + VLA} (B) in Table~\ref{tab:planner} (67/72 points).
In the middle frame, the orange can is already on the bottom tier reserved for toys.}\label{fig:planner}
\end{figure}

\textbf{Complex instructions.}
D uses the same models in all four roles as B.
We test each instruction once.
All three constrain pickup order and placement.
Only the third assigns shelves by color.

\plannerprompt{height}{Round 1\\Height}{Move the items on the table to the black three-tier rack.
Put the three drink bottles on the top shelf, the three cans on the middle shelf and the three plush toys on the bottom shelf.
Pick up the items from \shelfcue{tallest to shortest}.
Fill each shelf from \shelfcue{right~to~left}.
Use only the VLA.
Do not use primitive actions.}
\plannerprompt{hue}{Round 2\\Color}{Move the items on the table to the black three-tier rack.
Put the three drink bottles on the top shelf, the three cans on the middle shelf and the three plush toys on the bottom shelf.
Pick up the \shelfcue{red} items first, followed by \shelfcue{amber}, \shelfcue{orange}, \shelfcue{yellow}, \shelfcue{brown} and any remaining colors.
Fill each shelf from \shelfcue{left~to~right}.}
\plannerprompt{distance}{Round 3\\Proximity}{Move the items on the table to the black three-tier rack.
Put \shelfcue{brown, amber and yellow} items on the top shelf, \shelfcue{red} items on the middle shelf and \shelfcue{orange and purple} items on the bottom shelf.
Pick up the items \shelfcue{closest to you first}.
On each shelf, place one item on the left, one in the center and one on the right, \shelfcue{in any order}.}

\textbf{Scoring.}
We award up to two points for each of the nine retractions, raising the maximum from 54 in Sec.~\ref{sec:coaching} to 72.
A retraction earns one point if it disturbs another object or leaves the gripper at the wrong angle.
We do not score transfer order.

\begin{minipage}{\linewidth}
\captionof{table}{Model roles and performance on the nine-object shelving task in auto mode.
R1--R3 give scores out of 72.
Times are in minutes and seconds.
A dash marks an unused role or an unavailable result.}\label{tab:planner}
\centering\small\setlength{\tabcolsep}{0pt}
\renewcommand{\arraystretch}{1.13}
\makeatletter
\newcommand{\shelfB}[1]{\leavevmode\smash{\rlap{\color{totalTint}\rule[-\dp\@arstrutbox]{\linewidth}{\dimexpr\ht\@arstrutbox+\dp\@arstrutbox\relax}}}\makebox[\linewidth][c]{#1}}
\makeatother
\newcommand{\shelfHead}[1]{\smash{\raisebox{-.6\baselineskip}{\textbf{#1}}}}
\begin{tabular}{@{}>{\hspace{4pt}}p{.15\linewidth}*{4}{>{\centering\arraybackslash}p{.166\linewidth}}>{\centering\arraybackslash}p{.186\linewidth}@{}}
\headband{34}\toprule
\shelfHead{Method} & \multicolumn{4}{c}{\textbf{Planner + VLA}} & \shelfHead{Planner + SDK}\\
 & A & \shelfB{\textbf{B}} & C & D & \\
\midrule
Planner      & GPT-6.1 Sol   & \shelfB{GPT-6.1 Sol}   & GPT-6.1 Sol & GPT-6.1 Sol   & GPT-6 Astra\\
Orchestrator & ---           & \shelfB{GPT-6.1 Terra} & ---         & GPT-6.1 Terra & ---\\
Monitor      & GPT-6.1 Terra & \shelfB{GPT-6.1 Terra} & ---         & GPT-6.1 Terra & ---\\
Executor     & Lumo-2-PT     & \shelfB{Lumo-2-PT}     & Lumo-2-PT   & Lumo-2-PT     & SDK primitives\\
\midrule
Instruction  & Basic & \shelfB{Basic} & Basic & Complex & Basic\\
\midrule
R1 & 66 & \shelfB{67} & 60\rlap{$^{*}$} & 62 & 13\\
R2 & 64 & \shelfB{66} & 58 & 62 & 36\\
R3 & --- & \shelfB{67} & --- & 62 & ---\\
Mean (\%) & 90.3 & \shelfB{\textbf{92.6}} & 81.9\rlap{$^{*}$} & 86.1 & 34.0\\
Mean time & 14:22 & \shelfB{\textbf{7:31}} & 17:59 & 9:37 & ---\\
\bottomrule
\end{tabular}
\par\smallskip\raggedright\footnotesize\setlength{\parskip}{2pt}
\textbf{Planner + VLA.} Sol generates one instruction at a time in A and C.
In B and D, Terra generates a sequence per object in advance.
The harness sends each instruction to Lumo-2-PT (Bandit) in turn.
Terra monitors each call in A, B and D.\par
\textbf{Planner + SDK.} We stopped both runs before completion, each after more than 30 minutes.\par
$^{*}$In C, we limit each VLA call to 15\,s in Round~1 and 10\,s in Round~2.
We use the reported totals of 60 and 58.
In Round~1 the category subtotals sum to 57 and the item scores to 55.
\end{minipage}

A averaged 90.3\% in 14 min 22 s and B 92.6\% in 7 min 31 s (Table~\ref{tab:planner}).
We cannot attribute the 47.7\% reduction in mean time to advance preparation alone.
In B, Terra took over instruction generation from Sol and lemon tea replaced an apple cider vinegar drink.

Replacing the monitor in A with a time limit (C) yielded 81.9\% in 17 min 59 s on average.
In A, the VLA retracted cleanly after all 18 transfers but scored zero for placing the orange can in both runs.
Each complex instruction in D earned 62/72 points (86.1\%).

In an earlier prototype, GPT-6 Astra could call motion primitives but chose Lumo-2 for most grasps and \piHalf{} to zip a backpack.
With SDK primitives alone, Astra scored 13/72 and 36/72 on shelving (34.0\% on average).
Unattempted actions earned zero.
The small sample and differences in both planner and tools limit the comparison with \mbox{Planner + VLA}.

\section{Discussion and future work}\label{sec:discussion}
Validation loss is an imperfect guide to success on the robot.
In Sec.~\ref{sec:bandit-evaluation}, the bandit lowered validation loss for 11 of the 15 action-types but raised it for \textit{stabilize/support} and \textit{operate zipper} (Fig.~\ref{fig:loss}).
On the S1, however, the success rates for these two action-types rose from 4/5 to 5/5 and from 2/5 to 3/5, respectively (Table~\ref{tab:actions}).
In each case, the difference is a single success in five trials, so the size of the effect remains uncertain.

To realize the full potential of a trained VLA, we need a harness that lets the planner check the outcome of each instruction and correct execution errors.
Consider the second packing run in manual mode (Sec.~\ref{sec:coaching}).
The right gripper put the strawberry figurine in the backpack, but the left gripper failed to hold the bag open.
In auto mode, a monitor could check the camera images before insertion and alert the planner if the left gripper misses the rim.
The planner could then ask the VLA to grasp the rim while keeping the strawberry in the right gripper.

The shelving task illustrates a different kind of error (Sec.~\ref{sec:planner}).
In Fig.~\ref{fig:planner}, the orange can is on the bottom shelf.
By comparing the observed arrangement with the user's goal, the planner could ask the VLA to move the can to the middle shelf before placing the toys.
How often the system can detect and correct such errors remains an open question.

We see great promise in bandit-based adaptive sampling over carefully defined action-types.
By pooling examples of the same movement across tasks, we let the bandit adjust how often the VLA practices that movement.
We will use this approach to post-train VLAs on much larger collections of robot demonstrations.
Our goal is to make these models follow fine-grained instructions more reliably.

\namedanchor{Acknowledgments}\label{sec:acknowledgments}
\section*{Acknowledgments}
\begingroup\raggedright
We thank Jianan Wang and Binyan Sun for providing and preparing the Lumo-2 base model.
We also thank Youya Xia and Feiyang Li for their help with data management and annotation,
and Aiden Zhou for supporting our cloud computing infrastructure.
We thank Jie Lai for his guidance and advice on this project.
We are grateful to \mbox{Zhaohui An}, Jinbo Zuo, Brian Yang, Yuan Dai, Xiong Yue, Bowen Li and many other colleagues for helpful discussions.
\par\endgroup

\namedanchor{Author list and contributions}\label{sec:authors}
\section*{Author list and contributions}
\begin{tabular}{@{}>{\bfseries}l@{\hspace{1em}}l@{}}
Data management & Yongxin Zhang, Shuai Song \\
Training algorithm and recipe & Xiaodong Ma, Shuai Song, Yongxin Zhang \\
Harness & Yipeng Liu, Zihao Zhan, Yuhao Wang, Yongji Fu \\
Simulators & Songyan Guo \\
Evaluation & Zihao Zhan, Yipeng Liu, Xiaodong Ma, Songyan Guo \\
Technical discussions & Cai Liang, Yongji Fu \\
Project leads & Yongxin Zhang, Peng Sun
\end{tabular}

\begingroup
\setlength{\parskip}{2pt}
\namedanchor{References}\label{sec:references}

\endgroup
\end{document}